\documentclass[10pt,letterpaper]{arxiv_banner}
\usepackage{wrapfig}

\paperlogo[11mm][0.05mm]{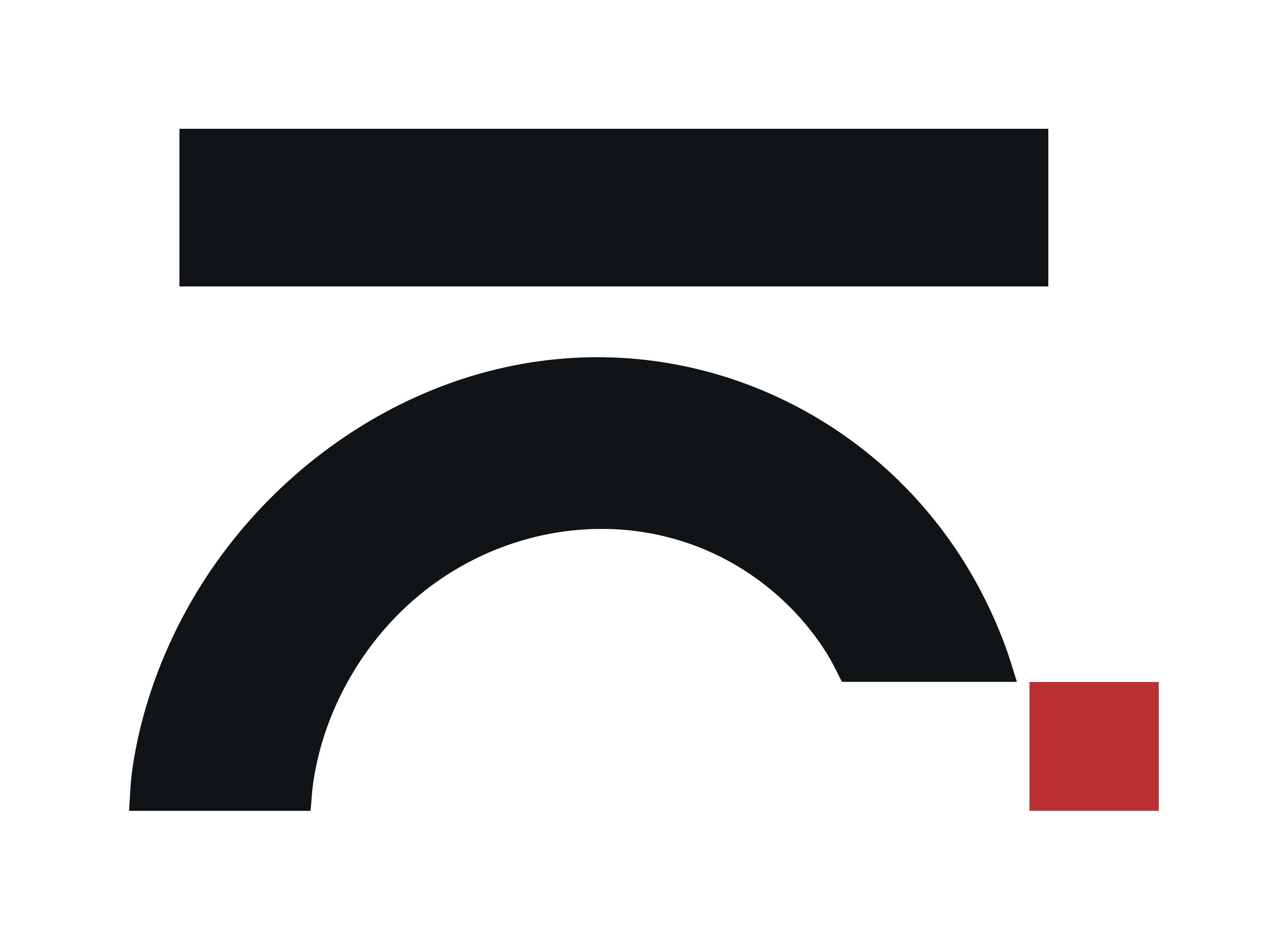}
\paperlogo[11mm]{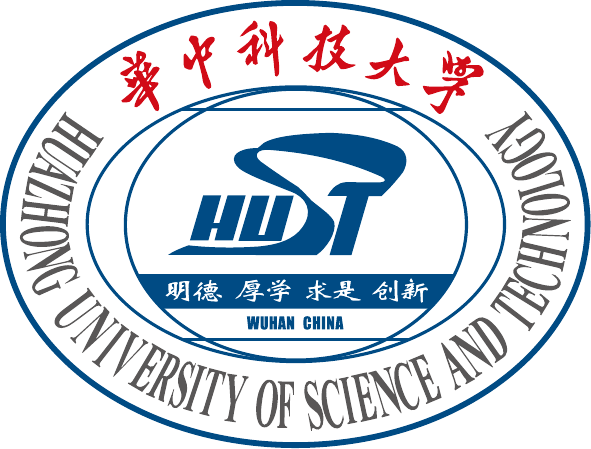}

\newcommand{\ours}{ArcheOne-3D}
\newcommand{\ourdata}{ArcheOne-3D-Data}
\newcommand{\eg}{\emph{e.g.}}
\newcommand{\ie}{\emph{i.e.}}

\title{\textcolor{accentcolor}{ArcheOne-3D}: Grounding Any 3D Object in the Wild}
\author[1,2]{Dingkang~Liang}
\author[1]{Sifan~Tu}
\author[1]{Yilin~Zhao}
\author[1]{Luofei~Tan}
\author[1]{Xin~Zhou}
\author[1]{\protect\\Xianjin~Wu}
\author[1]{Yiran~Guan}
\author[1,\dagger]{Xiang~Bai}
\affiliation[1]{Huazhong University of Science and Technology}
\affiliation[2]{ArcheOne AI}
\contact{\{\href{mailto:dkliang@hust.edu.cn}{\textcolor{black}{dkliang}}, \href{mailto:xbai@hust.edu.cn}{\textcolor{black}{xbai}}\}@hust.edu.cn}
\contribution[\dagger]{Corresponding author}

\abstract{
Multimodal large language models (MLLMs) have established a general-purpose interface for visual-language understanding, enabling strong performance across various vision tasks. However, most existing MLLMs remain fundamentally 2D-centric. These paradigms are insufficient for spatial intelligence systems that must interact with the physical world, where instructions should relate to objects in 3D. We present \ours, a 3D-native MLLM that extends the MLLM paradigm from 2D image-language understanding to instruction-guided 3D object grounding. Given an image and a natural-language instruction, \ours~ identifies the objects referred to by the instruction and directly outputs structured 3D bounding boxes. Moreover, it can interpret depth input to further enhance spatial perception. To support this capability, we introduce four natural language instruction-based 3D grounding tasks alongside conventional tasks using labels and 2D prompts, covering semantic reasoning and spatial understanding. We build a large-scale dataset spanning these tasks, containing 858K images and depth maps, 4.69M 3D boxes, and 8.50M instruction-response pairs, with an average of 5.47 boxes per image. Extensive experiments across seven instruction types and four grounding benchmarks show that \ours~ outperforms specialist monocular 3D grounding models and spatial understanding models, demonstrating strong instruction understanding and spatial localization capabilities. Notably, VLA models built on \ours~ improve the success rate on RoboTwin2.0 by 4.2\%, highlighting its potential for downstream task transformation.
}
\code{https://github.com/ArcheOne-AI/ArcheOne-3D}
\project{https://ArcheOne-AI.github.io/ArcheOne-3D}

\DeclareFontFamily{T1}{lmtable}{}
\DeclareFontShape{T1}{lmtable}{m}{n}{<-> ec-lmr10}{}
\DeclareFontShape{T1}{lmtable}{m}{it}{<-> ec-lmri10}{}
\DeclareFontShape{T1}{lmtable}{b}{n}{<-> ec-lmb10}{}
\newcommand{\tabletextsize}{%
  \footnotesize\fontfamily{lmtable}\selectfont
  \let\bffont\relax
  \microtypesetup{protrusion=false}%
}
\DeclareCaptionFont{tablefont}{\tabletextsize\spaceskip=.3em plus .15em minus .1em\relax}
\AtBeginEnvironment{table}{\captionsetup{font=tablefont}}
\newsavebox{\oodresultsbox} 

\AtBeginEnvironment{tabular}{\tabletextsize}
\AtBeginEnvironment{tabular*}{\tabletextsize}
\AtBeginEnvironment{tabularx}{\tabletextsize}
\newcommand{\twolineheader}[2]{%
  \begin{tabular}{@{}c@{}}#1\\[-1pt]#2\end{tabular}%
}
\newcommand{\rowspanheader}[1]{%
  \multirow{2}{*}[\dimexpr-\aboverulesep-0.1em\relax]{#1}%
}

\begin{document}
\maketitle

\section{Introduction}
\label{sec:intro}

Monocular 3D object grounding aims to identify and localize referred objects in metric 3D space from single-image observations. As a fundamental capability for spatial perception, it plays an essential role in applications such as embodied manipulation and autonomous driving. Existing specialized detectors~\cite{zhan2024mono3dvg,zhang2025detect,yao2026open,yang20253d,huang2026wilddet3d} can accurately predict 3D bounding boxes but lack the ability to follow natural-language instructions, limiting their generalization to more flexible and complex grounding scenarios.

In real-world scenarios, instructions often involve identifying specific object instances from natural-language descriptions. More challenging cases require inferring target objects from implicit semantic queries through commonsense reasoning. Besides, targets may be specified through spatial relationships in metric 3D space that differ from their apparent relationships in 2D image projections. These scenarios extend monocular 3D grounding beyond conventional object detection, requiring the integration of semantic understanding and reasoning with precise 3D localization. Specialist detectors struggle to handle such tasks involving free-form natural-language instructions. In contrast, multimodal large language models (MLLMs)~\cite{alayrac2022flamingo,li2023blip2,liu2024llava,wang2024qwen2vl,chen2024internvl,openai2023gpt4} offer a promising foundation for this integration through their strong language understanding and reasoning capabilities.

Existing MLLM-based visual 3D detectors adopt a chain-of-sight~(CoS) paradigm that first localizes 2D regions and then lifts them to 3D bounding boxes~\cite{cho2025cubellm,cheng2026gr3d,man2026locateanything3d}, achieving strong detection performance while demonstrating the ability to identify targets from complex instructions. Despite this, target identification still occurs in 2D image space, and the model primarily learns to lift an already identified 2D target into 3D. Meanwhile, some spatial foundation models~\cite{li2026rynnbrain,yang2026visual} can directly predict 3D bounding boxes from visual observations and understand natural language. However, their grounding capabilities remain limited to categories, leaving instruction understanding and 3D localization insufficiently integrated. In contrast, we aim to build a 3D-native MLLM that localizes target objects identified by a complex instruction in 3D space from visual observations and directly outputs their bounding boxes. Moreover, it should also be able to interpret and leverage spatial data, such as metric depth, to enhance grounding performance.

\begin{figure}[t]
    \centering
    \includegraphics[width=\linewidth]{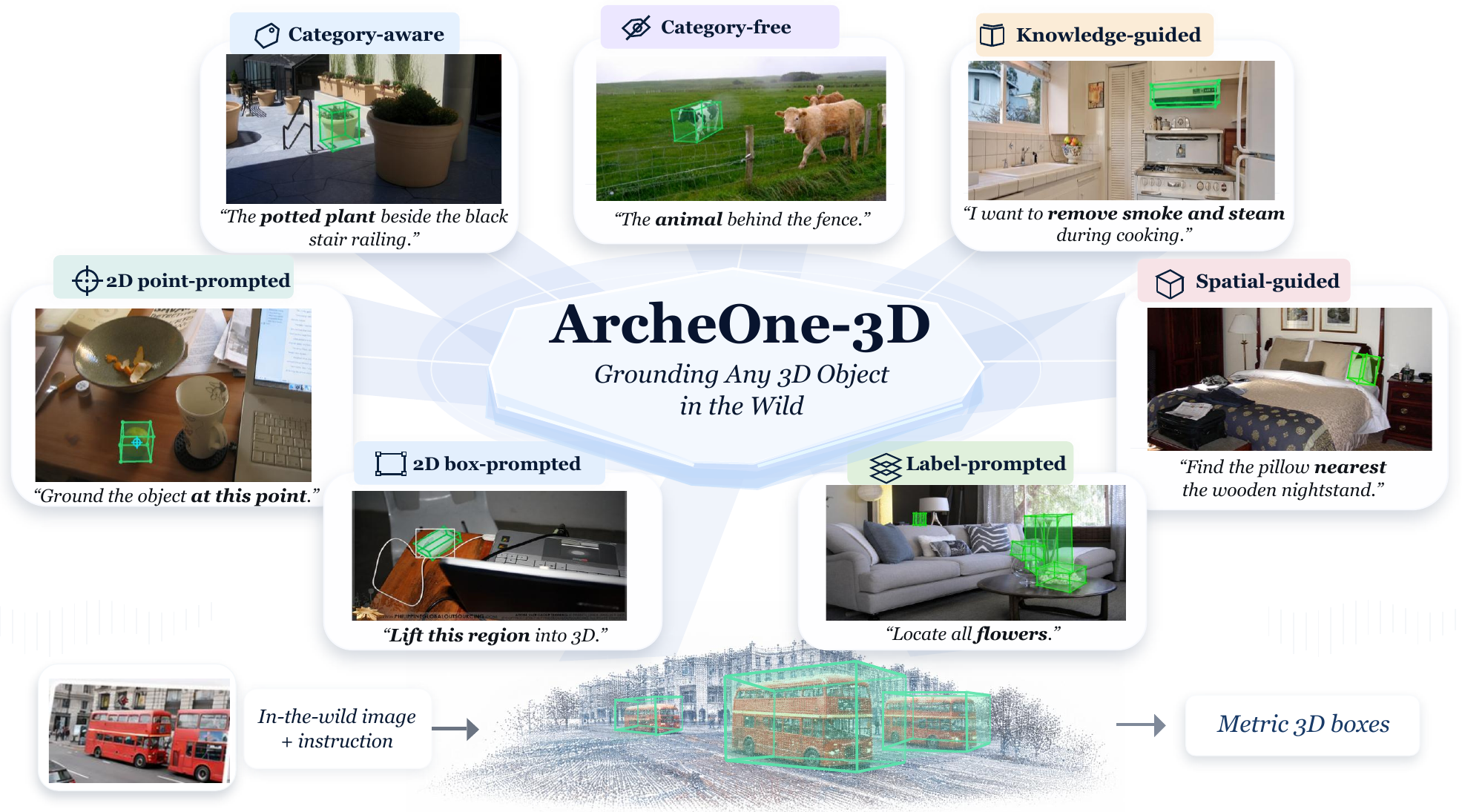}
    \caption{\ours~ grounds any 3D object in the wild through a unified multimodal instruction interface. Given an in-the-wild image, it supports label-aware and category-free referring expressions, knowledge- and spatial-reasoning queries, point and 2D-box prompts, and category-conditioned exhaustive grounding, producing metric 3D bounding boxes for the target objects.}
    \label{fig:intro}
\end{figure}

We posit that MLLMs inherently have the potential to learn native 3D grounding without additional representation-enhancement designs. However, the lack of large-scale instruction-guided 3D grounding datasets limits the realization of this potential. Existing instruction-guided monocular 3D grounding datasets~\cite{cho2025cubellm,cheng2026gr3d,liu2021refer,zhan2024mono3dvg} offer limited instruction diversity and category coverage, hindering their real-world applicability.
The large-scale 3D detection datasets~\cite{huang2026wilddet3d,brazil2023omni3d}, in contrast, provide large-scale 3D detection annotations across diverse scenes and extensive object categories, but support only simple category labels and 2D prompts. To address these limitations, we introduce \ourdata~, comprising 858K images with corresponding depth maps and 4.69M object-level 3D bounding boxes, spanning diverse indoor and outdoor scenes and 13.5K object categories. Using image content and original simple annotations, we construct 8.50M high-quality instruction-response pairs.

Then, we train \ours~ on our dataset to understand diverse natural-language instructions and directly predict, in textual form, the 3D bounding boxes of the referred objects from monocular observations. \ours~ uses only input adaptation modules for depth inputs and 2D prompts, without additional mechanisms for box-prediction optimization, yet acquires strong spatial perception entirely through large-scale training on \ourdata.
As illustrated in Fig.~\ref{fig:intro}, \ours~ grounds arbitrary objects in the wild from free-form instructions. Beyond conventional grounding with category labels and 2D prompts across diverse indoor and outdoor scenes, it identifies instances from natural-language descriptions, and even handles challenging knowledge and spatial reasoning tasks by inferring implicit intentions and understanding 3D spatial relationships.

Extensive experiments across multiple tasks and benchmarks demonstrate \ours's capabilities and generalizability. We achieve an overall 3D AP of 27.3\% for in-domain evaluation, substantially outperforming spatial foundation models~\cite{li2026rynnbrain,yang2026visual} and specialist detectors~\cite{huang2026wilddet3d,zhang2025detect}.
Besides, incorporating depth input substantially improves the metric to 66.4\%, showing its ability to effectively leverage explicit spatial information.
On previously unseen scenes and object categories, we also display strong performance.
In addition, VLA policies~\cite{community2026starvla} initialized from \ours~ improve the success rate on RoboTwin2.0~\cite{chen2025robotwin} by 4.2\%, suggesting the transferability of its spatial capabilities to embodied manipulation.
Our contributions are summarized as follows:
\begin{itemize}[leftmargin=*]
    \item We construct \ourdata, a large-scale monocular 3D grounding dataset comprising 8.50M instruction-response pairs, jointly developing instruction following and spatial grounding.
    \item We propose \ours, a 3D-native MLLM that accepts diverse natural language instructions and grounds any 3D object in the wild.
    \item We demonstrate that large-scale training alone equips MLLMs with native 3D perception, which transfers to embodied tasks and yields substantial performance gains.
\end{itemize}

\section{Related Work}
\label{sec:related}

\textbf{Monocular 3D Grounding.}
While conventional monocular 3D detection methods achieve accurate 3D box prediction, their generality is limited by closed-set categories and restricted scene coverage~\cite{zhang2023monodetr,gu2022homography,huang2022monodtr}. To address limited scene diversity in training data, Omni3D~\cite{brazil2023omni3d} combines multiple 3D detection datasets and trains a general-purpose model. Recent research shifts toward open-vocabulary (OV) detection. OVM3D-Det~\cite{huang2024training} constructs 3D training data using a 2D OV detector and 3D pseudo-point clouds, OVMono3D~\cite{yao2026open} combines 2D detection with 3D lifting, and 3D-MOOD~\cite{yang20253d} enables end-to-end joint training of 2D and 3D OV detection. Furthermore, DetAny3D~\cite{zhang2025detect} uses 2D and category guidance for general-purpose 3D object grounding, and Mono3DVG~\cite{zhan2024mono3dvg} explores description-driven 3D grounding. Recently, Huang et al.~\cite{huang2026wilddet3d} introduced the largest 3D object detection dataset to date, spanning 1M images, 3.91M 3D boxes, and 13.5K categories. Building on this dataset, they developed WildDet3D~\cite{huang2026wilddet3d}, a unified geometry-aware model that natively accepts text and 2D prompts and supports optional depth input at inference time, enabling 2D and 3D grounding across diverse scenes.

Although these efforts achieve strong object recognition and 3D box prediction performance, their lack of integration with MLLMs limits their ability in complex semantics handling and task generalization. In contrast, we construct an instruction-guided 3D detection dataset and develop a 3D-native MLLM, identifying targets from natural-language instructions and directly predicting their 3D bounding boxes. This paradigm enables instruction understanding and reasoning while supporting the transfer of spatial localization capabilities to other tasks.

\textbf{3D-native MLLMs.}
Conventional MLLMs primarily recognize objects within the image plane~\cite{alayrac2022flamingo, li2023blip2, liu2024llava, wang2024qwen2vl, openai2023gpt4}, struggling to understand locations and sizes in the 3D world. Some approaches~\cite{cheng2024spatialrgpt,liu2026ssr,ma2024spatialpin} incorporate depth information to support spatial understanding, while others~\cite{chen2024spatialvlm,ma2025spatialllm,song2025robospatial} construct spatial-aware data to help models learn 3D cognition. However, their outputs remain textual descriptions without precise metric spatial grounding. Trained on large-scale monocular 3D grounding data, Cube-LLM~\cite{cho2025cubellm} predicts 3D bounding boxes from video input guided by natural language. LLMI3D~\cite{yang2026llmi3d} improves 3D box prediction accuracy through a regression head, while LocateAnything3D~\cite{man2026locateanything3d} and GR3D~\cite{cheng2026gr3d} use intermediate 2D predictions as a chain of thought to further enhance grounding performance. Recently, spatial foundation models~\cite{yang2026visual,li2026rynnbrain} leverage large-scale multitask data, including grounding data, to develop visual-spatial perception transferable to downstream tasks.

Most of these methods focus on 3D grounding guided by labels or 2D prompts. Although they support semantic understanding and spatial localization, they do not integrate the two capabilities. In contrast, we propose a dataset spanning diverse instruction types and use it to develop a 3D-native MLLM that incorporates depth information and complex instruction understanding to directly predict 3D bounding boxes. Notably, although Cube-LLM~\cite{cho2025cubellm} also explores reasoning-guided 3D grounding, its dataset covers far fewer scenes and categories than ours, and its code and dataset have not yet been publicly released.

\begin{table}[t]
\centering
\setlength{\tabcolsep}{3pt}
\caption{Comparison with representative 3D detection and grounding datasets. ``Language'' reports the available text type. \mbox{\ours}-Data is the largest image-based 3D instruction dataset in this comparison and offers the broadest instruction interface.}
\label{tab:dataset_comparison}
\begin{tabular*}{\linewidth}{@{\extracolsep{\fill}}llrrrcl@{}}
\toprule
Dataset &
Scene type &
Images &
3D boxes &
Categories &
Language &
Primary task \\
\midrule
KITTI~\cite{geiger2012kitti} & Driving & 7.5k & $\sim$80K & 3 & Category & Closed-set 3D detection \\
SUN RGB-D~\cite{song2015sunrgbd} & Indoor RGB-D & 10k & $\sim$64K & 37 & Category & Indoor 3D detection \\
nuScenes~\cite{caesar2020nuscenes} & Driving & 169k & $\sim$1.4M & 23 & Category & Multi-view 3D detection \\
COCO-3D~\cite{miao2025towards} & In-the-wild&18k&92k&80&Category& Image-based 3D detection \\
Omni3D~\cite{brazil2023omni3d} & In-the-wild & 234K & ~3M & 98 & Category & Image-based 3D detection \\
WildDet3D-Data~\cite{huang2026wilddet3d} & In-the-wild  & 1M & 3.91M & 13.5K & Category & Promptable 3D detection \\
SUNRefer~\cite{liu2021refer} & Indoor RGB-D & 7.7k & 7.7K & 227 & 38.5K instructions & Indoor 3D grounding \\
Mono3DRefer~\cite{zhan2024mono3dvg}  & Driving & 2k & 8K & 9 & 41.1K instructions & Driving scene 3D Grounding \\
\ourdata~ & In-the-wild & 858K & 4.69M & 13.5K & 8.50M instructions & Grounding any 3D object\\
\bottomrule
\end{tabular*}
\end{table}

\section{\ourdata~Dataset}
\label{sec:data}

To support instruction-guided monocular 3D grounding in the wild, training data must provide both extensive visual-geometric coverage and diverse language instructions. Existing large-scale 3D datasets~\cite{brazil2023omni3d,huang2026wilddet3d} cover diverse scenes and object categories but primarily support grounding through category labels or 2D prompts. Meanwhile, instruction-guided 3D grounding datasets~\cite{zhan2024mono3dvg,liu2021refer} remain limited in scale and instruction diversity. To bridge this gap, we construct \ourdata, a large-scale in-the-wild dataset equipped with diverse natural language instructions. \ourdata~ comprises 858K images with corresponding depth maps, 4.69M 3D bounding boxes spanning 13.5K object categories, and 8.50M instruction-response pairs, providing unified supervision for locating arbitrary objects from diverse prompts and free-form natural-language instructions. Tab.~\ref{tab:dataset_comparison} compares our dataset with representative 3D detection and grounding datasets.

\subsection{Diverse 3D Grounding Tasks}
\begin{wraptable}[10]{r}{0.35\linewidth}
\vspace{-\intextsep}
\centering
\captionsetup{font=tablefont,position=top,skip=4pt}
\caption{Distribution of instruction types.}
\label{tab:instruction_distribution}
\setlength{\tabcolsep}{9pt}
\begin{tabular*}{\linewidth}{@{\extracolsep{\fill}}lrr@{}}
    \toprule
    \textbf{Instruction type} & \textbf{Samples} & \textbf{Ratio} \\
    \midrule
    Label Prompt & 2.01M & 23.7\% \\
    2D Box Prompt & 2.45M & 28.8\% \\
    2D Point Prompt & 1.29M & 15.2\% \\
    Category-aware & 1.30M & 15.3\% \\
    Category-free & 623K & 7.3\% \\
    Knowledge-guided & 313K & 3.7\% \\
    Spatial-guided & 507K & 6.0\% \\
    \midrule
    Total & 8.50M & 100.0\% \\
    \bottomrule
\end{tabular*}
\end{wraptable}
In real-world applications, grounding involves diverse instructions, ranging from explicit object categories to implicit user intentions. To accommodate these scenarios, we define seven 3D grounding tasks within a unified instruction-response framework, comprising three conventional detection tasks and four natural-language-guided grounding tasks. Tab.~\ref{tab:instruction_distribution} summarizes their distribution.

\textbf{Conventional Prompted Grounding.}
We include three established forms of object specification, named label-prompted, 2D box-prompted, and 2D point-prompted grounding. Label-prompted grounding requires locating all instances of a specified category, whereas 2D box and point prompts identify specific instances through their image-plane locations. These tasks establish direct correspondences between explicit prompts and metric 3D geometry.

\textbf{Instruction-Guided Grounding.}
Beyond the above simple prompts, we introduce four tasks that require identifying target objects from natural-language instructions. Category-aware description grounding refers to objects through category labels and distinguishing visual attributes, while category-free description grounding removes explicit category cues, requiring the target to be identified from its description alone. Knowledge reasoning grounding extends this capability to implicit instructions, where the intended object must be inferred from contextual knowledge or user needs rather than directly described. Finally, spatial reasoning grounding requires identifying objects through their relationships with other instances in metric 3D space.

\begin{figure}[t]
    \centering
    \includegraphics[width=0.90\linewidth]{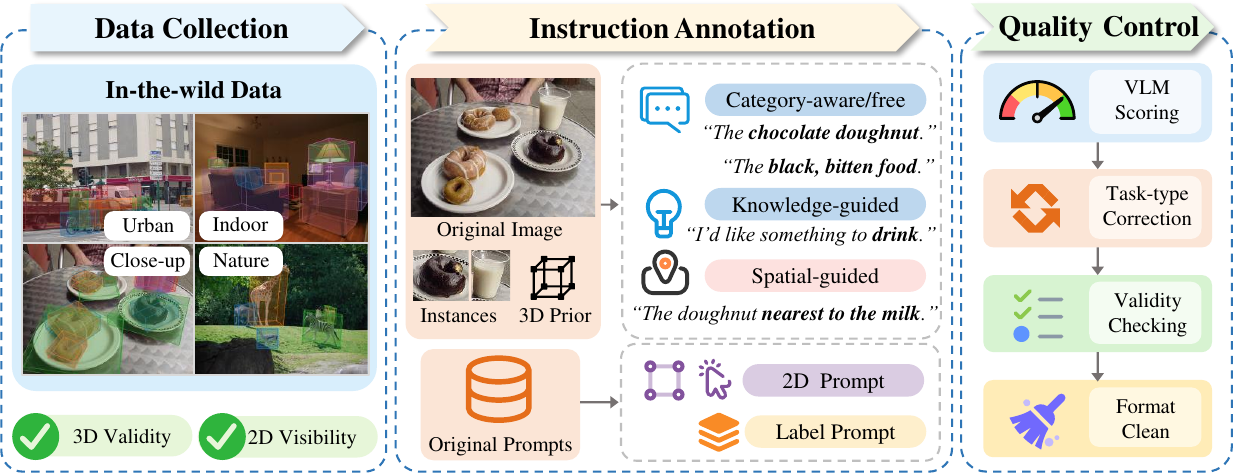}
    \caption{Construction pipeline of \ourdata. }
    \label{fig:construction_pipeline}
\end{figure}

\subsection{Dataset Construction}

As illustrated in Fig.~\ref{fig:construction_pipeline}, we construct \ourdata~ through a three-stage pipeline that balances data diversity and annotation reliability. First, we filter objects from in-the-wild image databases~\cite{huang2026wilddet3d,brazil2023omni3d} based on geometric validity and visibility to ensure reliable 3D supervision. Next, we leverage MLLMs to generate diverse target descriptions, ranging from observable attributes such as appearance to functional properties requiring knowledge-based reasoning. We also combine these descriptions with 3D annotations to construct spatial reasoning instructions. For conventional grounding tasks, we construct instructions by inserting normalized 2D prompts and category annotations into predefined templates.
Finally, we perform quality control through MLLM-based assessment and rule-based validation. The MLLM judge evaluates instruction–target correspondence, while category mentions determine each sample’s task assignment. We additionally check whether each instruction uniquely identifies its target and remove malformed samples and duplicate records, yielding reliable instruction-response pairs across all seven grounding tasks.

\begin{figure}[t]
\centering
\includegraphics[width=\linewidth]{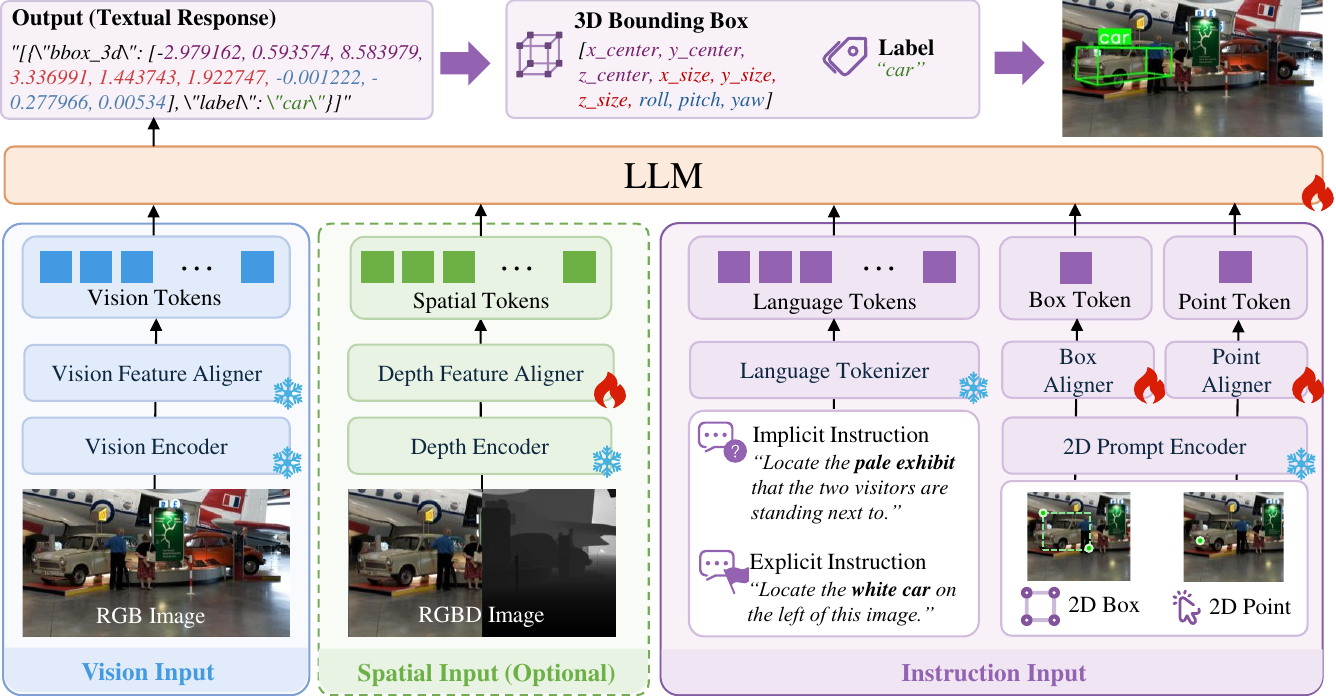}
\caption{Architecture of \ours~. The RGB image is processed by a vision encoder to extract visual tokens, while an optional RGB-D branch provides spatial tokens to enhance metric 3D perception. Natural-language instructions are incorporated as text tokens, whereas 2D point and box prompts are dedicatedly encoded to preserve their spatial information.  The model learns to understand diverse instructions and directly generate structured 3D bounding boxes with object labels in textual form.}
\label{fig:framework}
\end{figure}

\section{\ours~}
\label{sec:method}
We formulate instruction-guided monocular 3D grounding as a multimodal question-answer task. Given an observation and an instruction, the model must identify the referred objects and directly output their metric 3D bounding boxes.
As illustrated in Fig.~\ref{fig:framework}, \ours~is built upon the Qwen3.5~\cite{qwen3.5} architecture. We introduce a few key modifications to enable the model to leverage depth data, interpret continuous 2D coordinates, and train it to directly output structured 3D predictions in textual form.

\subsection{Multimodal Input Encoding}

\textbf{Visual Encoding.} We follow the standard Qwen3.5~\cite{qwen3.5} vision pipeline to extract visual features from the RGB image and project them into the LLM embedding space.
These representations capture object appearance and scene context, providing the semantic basis for identifying targets from diverse instructions, but lack metric spatial information.

\textbf{Spatial Encoding.} While RGB images provide rich semantic cues for object identification, recovering metric 3D geometry from monocular observations remains inherently ambiguous. We alleviate this ambiguity through an optional depth branch that provides explicit geometric information. To preserve the ability to infer spatial structure from visual observations alone, we treat depth features as a separate set of input tokens rather than fusing them directly with depth features~\cite{cheng2026gr3d}, allowing the model to use depth information adaptively. Specifically, we employ a Lingbot-Depth~\cite{tan2026masked} to extract spatial features from RGB-D inputs. Compared with RGB-only~\cite{lin2025depth} and depth-only~\cite{patel2026defm} approaches, this design combines metric geometry with RGB semantics to produce appearance-aware depth representations.
We then spatially align the resulting features with the visual tokens via bilinear interpolation and project them into the LLM embedding space using a learnable aligner.

\textbf{Instruction Encoding.} Following the conventional visual question answering paradigm, we incorporate natural-language instructions and camera parameters into a textual template, which is tokenized and appended to the visual and spatial tokens. This unified interface enables diverse semantic instruction injection. However, discrete tokenization may obscure the numerical continuity and spatial proximity of continuous 2D coordinates, potentially compromising precise localization. To address this limitation, we employ a dedicated 2D prompt encoder from SAM2~\cite{ravi2024sam2} to transform point and box coordinates into spatially sensitive features. We then project these features into the LLM embedding space through separate learnable aligners, preserving fine-grained spatial information for accurate 2D referring. In contrast, camera parameters are encoded directly as text, since the global geometry they provide is partly reflected in visual observations and does not require the numerical precision of externally supplied 2D prompts.

\subsection{Output Construction}
For each referred object, the model generates a json-formed response, representing its 3D bounding box as
\begin{equation}
    \hat{\mathbf{b}}=(\hat{\mathbf{c}},\hat{\mathbf{d}},\hat{\mathbf{R}}),
\end{equation}

where $\hat{\mathbf{c}}=(\hat{x},\hat{y},\hat{z})$ denotes the 3D center, $\hat{\mathbf{d}}=(\hat{w},\hat{h},\hat{l})$ denotes the physical dimensions, and $\hat{\mathbf{R}}$ denotes the object orientation. Each prediction also includes the object label.

Unlike approaches that predict image-plane coordinates and then recover 3D geometry~\cite{cho2025cubellm,man2026locateanything3d,cheng2026gr3d}, our model directly grounds objects in the metric 3D world. Through large-scale training, it learns direct correspondences between instruction semantics and metric 3D coordinates.

\subsection{Training Strategy}
\textbf{Multi-task Training.} We adopt a single-stage training strategy that jointly optimizes the model on all seven grounding tasks. These tasks provide complementary supervision: conventional prompts establish direct correspondences between visual targets and 3D geometry, while complex instructions encourage the model to associate semantic understanding and reasoning with spatial localization. All tasks share a unified structured 3D output format and are optimized using the standard autoregressive language modeling objective, without task-specific heads or geometric losses.

\textbf{Depth-optional Training.} During training, we randomly provide depth information for only a subset of samples. Although Lingbot-Depth can also extract spatial representations from RGB images alone, we bypass the entire spatial branch for samples without depth input to avoid dependence on an external pretrained spatial encoder, encouraging the LLM backbone to learn metric 3D estimation directly from visual observations while still leveraging depth when available. When transferring to downstream tasks, \ours~can directly discard the depth and 2D prompt encoders, allowing seamless integration into existing architectures.

\section{Experiments}
\label{sec:experiments}

\subsection{Implementation Details}
We initialize \ours~ from Qwen3.5-4B~\cite{qwen3.5} and train all parameters of the LLM and the newly adopted aligners, while keeping the vision encoder and the Lingbot-Depth encoder frozen. Continuous 2D point and box prompts are encoded by the prompt encoder of SAM2.1~\cite{ravi2025sam} (Hiera-L) with a feature dimension of 256 and then projected into the LLM embedding space. Following Sec.~\ref{sec:method}, we randomly remove spatial tokens from half of the training samples.

We train on the full instruction set of \ourdata~ for 2 epochs in bf16 with full-parameter fine-tuning. We use AdamW with a peak learning rate of $1\times10^{-5}$, a 5\% warmup followed by cosine decay.

\begin{table}[t]
\centering
\captionsetup{skip=4pt}
\caption{Main results on our evaluation set.
``Overall'' is the mean across all tasks.
All values are percentages, and higher is better.}
\label{tab:main_results}

\setlength{\tabcolsep}{2.25pt}
\setlength{\aboverulesep}{1pt}
\setlength{\belowrulesep}{1pt}
\begin{tabular*}{\linewidth}{@{\extracolsep{\fill}}l*{16}{c}@{}}
\toprule

\rowspanheader{Method}
& \multicolumn{2}{c}{\twolineheader{2D Box}{Prompt}}
& \multicolumn{2}{c}{\twolineheader{2D Point}{Prompt}}
& \multicolumn{2}{c}{\twolineheader{Label}{Prompt}}
& \multicolumn{2}{c}{\twolineheader{Category-aware}{Description}}
& \multicolumn{2}{c}{\twolineheader{Category-free}{Description}}
& \multicolumn{2}{c}{\twolineheader{Knowledge}{Reasoning}}
& \multicolumn{2}{c}{\twolineheader{Spatial}{Reasoning}}
& \multicolumn{2}{c}{Overall} \\
\cmidrule(lr){2-3}
\cmidrule(lr){4-5}
\cmidrule(lr){6-7}
\cmidrule(lr){8-9}
\cmidrule(lr){10-11}
\cmidrule(lr){12-13}
\cmidrule(lr){14-15}
\cmidrule(lr){16-17}
& $\mathrm{AP}_I$ & $\mathrm{AP}_D$
& $\mathrm{AP}_I$ & $\mathrm{AP}_D$
& $\mathrm{AP}_I$ & $\mathrm{AP}_D$
& $\mathrm{AP}_I$ & $\mathrm{AP}_D$
& $\mathrm{AP}_I$ & $\mathrm{AP}_D$
& $\mathrm{AP}_I$ & $\mathrm{AP}_D$
& $\mathrm{AP}_I$ & $\mathrm{AP}_D$
& $\mathrm{AP}_I$ & $\mathrm{AP}_D$ \\
\midrule
\multicolumn{17}{c}{\textit{Specialist Detectors}} \\
\midrule

DetAny3D~\cite{zhang2025detect}
& 2.3 & 6.0
& 1.9 & 6.3
& -- & --
& 1.9 & 5.4
& 1.7 & 4.9
& 1.4 & 4.4
& 1.2 & 2.6
& -- & -- \\

WildDet3D~\cite{huang2026wilddet3d}
& 9.9 & 20.5
& 7.4 & 20.7
& 8.9 & 19.9
& 7.0 & 15.3
& 6.7 & 14.4
& 1.4 & 4.0
& 3.3 & 8.6
& 6.4 & 14.8 \\

WildDet3D w/~depth~\cite{huang2026wilddet3d}
& \underline{22.8} & \underline{44.8}
& \underline{17.2} & \underline{44.2}
& \underline{19.5} & \underline{40.3}
& \underline{18.6} & \underline{38.1}
& \underline{17.9} & \underline{37.3}
& \underline{15.5} & \underline{33.1}
& \underline{9.6} & \underline{19.5}
& \underline{17.3} & \underline{36.8} \\

\midrule
\multicolumn{17}{c}{\textit{General MLLMs}} \\
\midrule

GPT6-Astra~\cite{openai2026gpt6astra}
& 2.8 & 8.1
& 2.2 & 6.2
& 2.6 & 7.8
& 2.5 & 7.7
& 2.9 & 7.6
& 2.2 & 7.0
& 1.3 & 2.9
& 2.4 & 6.8 \\

Qwen3.5-9B~\cite{qwen3.5}
& 0.4 & 1.6
& 0.5 & 1.6
& 1.3 & 4.9
& 1.0 & 3.5
& 0.9 & 3.7
& 1.1 & 3.5
& 0.3 & 1.1
& 0.8 & 2.8 \\

\midrule
\multicolumn{17}{c}{\textit{Spatial-aware MLLMs}} \\
\midrule

VST-7B-RL~\cite{yang2026visual}
& 0.7 & 2.7
& 0.6 & 3.1
& 1.5 & 5.2
& 1.6 & 5.5
& 1.5 & 5.2
& 1.3 & 4.4
& 0.5 & 2.1
& 1.1 & 4.0 \\

RynnBrain 1.1-2B~\cite{li2026rynnbrain}
& 6.8 & 21.4
& 5.2 & 20.4
& 4.2 & 14.5
& 6.5 & 19.4
& 6.0 & 17.1
& 3.7 & 12.9
& 1.5 & 3.8
& 4.8 & 15.7 \\

RynnBrain 1.1-9B~\cite{li2026rynnbrain}
& 8.5 & 22.4
& 6.4 & 21.3
& 5.8 & 15.3
& 7.2 & 19.6
& 7.5 & 19.6
& 6.3 & 17.0
& 3.0 & 7.7
& 6.4 & 17.6 \\

\midrule

\ours~
& 13.8 & 32.1
& 13.0 & 31.3
& 10.2 & 24.3
& 11.6 & 29.2
& 11.6 & 28.9
& 10.8 & 26.4
& 7.8 & 18.7
& 11.2 & 27.3\\

\ours{} w/~depth
& \textbf{43.3} & \textbf{80.3}
& \textbf{40.8} & \textbf{79.1}
& \textbf{30.7} & \textbf{58.6}
& \textbf{37.5} & \textbf{71.8}
& \textbf{36.0} & \textbf{68.8}
& \textbf{32.8} & \textbf{62.9}
& \textbf{22.9} & \textbf{43.1}
& \textbf{34.9} & \textbf{66.4} \\

\bottomrule
\end{tabular*}
\end{table}

\subsection{Benchmarks and Metrics}

\textbf{In-domain benchmark.}
Following the same pipeline in Sec.~\ref{sec:data}, we construct the test set from the images and annotations of WildDet3D-Bench~\cite{huang2026wilddet3d} to evaluate the ability to identify targets under diverse instructions and predict their 3D bounding boxes. Notably, we find that approximately 44.9\% of the images in WildDet3D-Bench originate from the \texttt{coco\_train} set, posing a potential risk of data leakage. We therefore exclude the involved samples from our benchmark for fair evaluation.

\textbf{Out-of-domain benchmarks.}
To evaluate the generalization ability of \ours~ across unseen data distributions, we consider three benchmarks, including ScanNet~\cite{dai2017scannet}, Stereo4D~\cite{jin2025stereo4d}, and SUNRefer~\cite{liu2021refer}. ScanNet provides out-of-distribution RGB-D observations of diverse indoor scenes, while Stereo4D contains real-world stereo videos featuring dynamic objects and unconstrained environments. SUNRefer provides natural-language referring expressions for objects in SUNRGB-D~\cite{song2015sunrgbd} scenes, enabling evaluation of 3D grounding with unseen instructions.

\textbf{Metrics.}
For monocular 3D grounding, we follow the benchmark protocol and hyperparameters used in WildDet3D-Bench~\cite{huang2026wilddet3d} to compute metrics. The IoU-based Average Precision ($\mathrm{AP}_I$) matches predictions to ground-truth boxes using 3D IoU and averages AP over thresholds from 0.05 to 0.50 in increments of 0.05. This metric jointly evaluates localization, size, and orientation,  providing a comprehensive assessment of geometric accuracy.
In contrast, the distance-based Average Precision ($\mathrm{AP}_D$) uses the center distance normalized by object size and averages AP over thresholds from 0.50 to 1.00 in increments of 0.05. It focuses on center localization, accommodating the wide range of object scales in unconstrained scenes.

\begin{figure}[t]
    \centering
    \includegraphics[width=\linewidth]{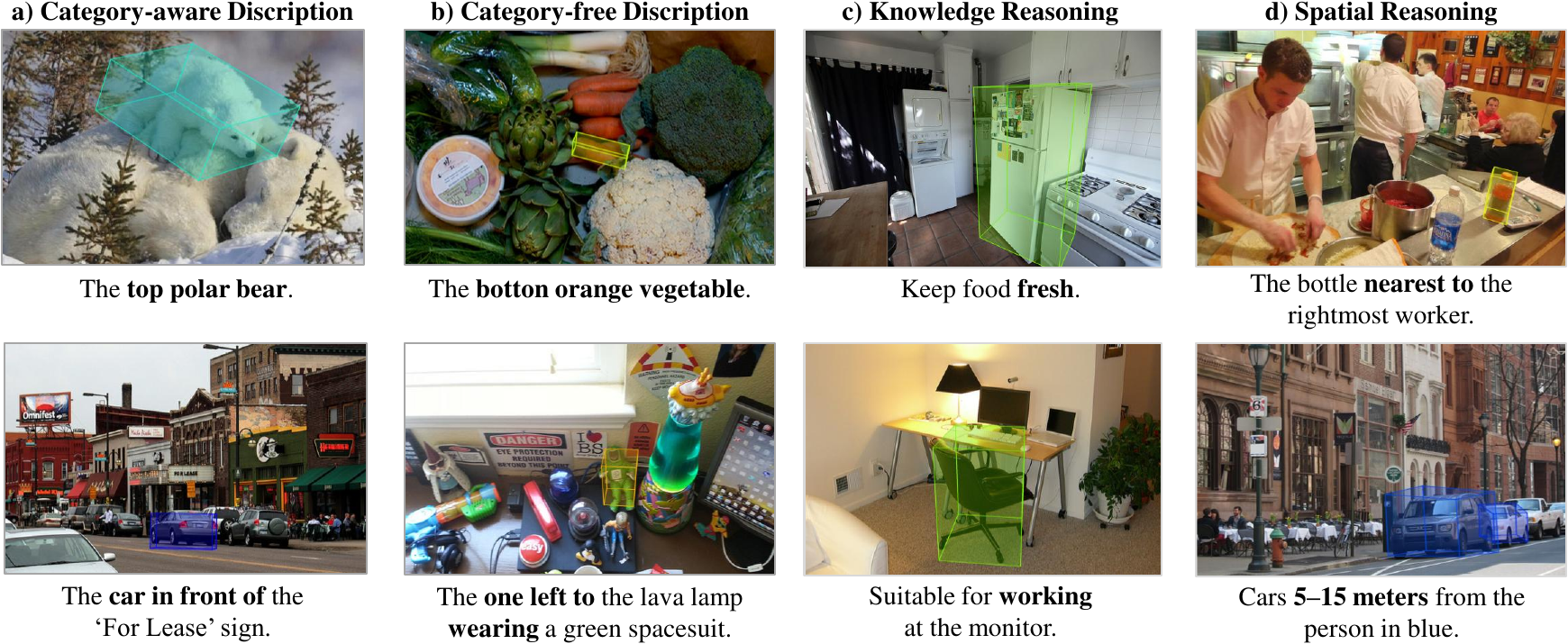}
    \caption{\ours~ interprets diverse types of instructions and outputs accurate 3D bounding boxes. (a) Identifying a target among candidates of a provided category. (b) Identifying a target solely from its description when the category is unspecified or overly broad. (c) Locating a target through commonsense reasoning. (d) Locating a target based on its spatial relationships with reference objects.}
    \label{fig:visualization}
\end{figure}

\subsection{In-domain Evaluation}

Tab.~\ref{tab:main_results} presents the results across seven grounding tasks. For specialist detectors such as DetAny3D~\cite{zhang2025detect} and WildDet3D~\cite{huang2026wilddet3d}, which cannot interpret natural language, we use Qwen3.5-4B~\cite{qwen3.5} to convert instructions into 2D box prompts, which the detector then lifts. Without depth input, \ours~ achieves overall AP$_I$ and AP$_D$ scores of 11.2\% and 27.3\%, respectively, outperforming both specialist detectors and spatial-aware MLLMs. Notably, despite having only 4B parameters, our model achieves 1.55$\times$ AP$_D$ and 1.75$\times$ AP$_I$ compared with the 9B RynnBrain1.1~\cite{li2026rynnbrain}, corresponding to improvements of 9.7\% and 4.8\%, respectively.

\begin{table}[t]
\centering
\caption{Out-of-domain Results.}
\label{tab:ood}

\setlength{\tabcolsep}{15pt}
\setlength{\aboverulesep}{1pt}
\setlength{\belowrulesep}{1pt}
\global\setbox\oodresultsbox=\hbox{%
\begin{tabular}{@{}l*{5}{c}@{}}
\toprule

\rowspanheader{Method}
& \multicolumn{2}{c}{ScanNet~\cite{dai2017scannet}}
& Stereo4D~\cite{jin2025stereo4d}
& \multicolumn{2}{c}{SUNRefer~\cite{liu2021refer}}
\\
\cmidrule(lr){2-3}
\cmidrule(lr){4-4}
\cmidrule(lr){5-6}
& $\mathrm{AP}_D$ & $\mathrm{ODS}$
& $\mathrm{AP}_D$
& $\mathrm{Acc}_{0.5}$ & $\mathrm{Acc}_{0.25}$
\\
\midrule

Cube-RCNN~\cite{brazil2023omni3d}
& 20.0 & 19.5
& -
& - & -\\

3D-MOOD~\cite{yang20253d}
& 28.8 & 31.5
& -
& - & -\\
OVMono3D-LIFT~\cite{yao2026open}
& - & -
& 9.9
& - & -\\
DetAny3D~\cite{zhang2025detect}
& - & -
& 7.1
& - & -\\
WildDet3D~\cite{huang2026wilddet3d}
& 56.5 & \underline{48.9}
& 7.5
& - & -\\
WildDet3D w/~depth~\cite{huang2026wilddet3d}
& \underline{57.6} & \textbf{50.2}
& \underline{27.7}
& - & -\\
ScanRefer~\cite{chen2020scanrefer}
& - & -
& -
& 20.3 & 45.0 \\

Refer-it-in-RGBD~\cite{liu2021refer}
& - & -
& -
& \underline{35.9} & 49.6\\

\midrule

\ours
& 36.4 & 32.1
& 6.0
& 28.8 & \underline{53.7}\\

\ours{} w/~depth
& \textbf{59.9} & \textbf{50.2}
& \textbf{47.7}
& \textbf{37.4} & \textbf{62.4}\\

\bottomrule
\end{tabular}%
}
\usebox{\oodresultsbox}
\end{table}

The advantages of \ours~ are particularly evident in instruction-guided grounding tasks. On label-prompted grounding, our method exceeds WildDet3D~\cite{huang2026wilddet3d}, the second-best non-depth method, by only 4.4\% in AP$_D$. For the challenging Knowledge Reasoning and Spatial Reasoning tasks, the improvements increase to 9.4\% and 10.1\%, respectively. This highlights its ability to integrate semantic and spatial reasoning with precise 3D grounding.

Finally, incorporating depth further improves overall AP$_D$ from 27.3\% to 66.4\%, while more than tripling AP$_I$ from 11.2\% to 34.9\%. Compared with WildDet3D~\cite{huang2026wilddet3d}, which is also equipped with depth, our method gains 29.6\% and 17.6\% in AP$_D$ and AP$_I$, respectively, demonstrating a stronger ability to leverage explicit geometric information for accurate 3D grounding.

Fig.~\ref{fig:visualization} presents our qualitative results under natural language instructions. Given diverse instructions, \ours~ effectively comprehends the referred targets and predicts accurate metric 3D bounding boxes.

\subsection{Out-of-domain Evaluation}
Tab.~\ref{tab:ood} evaluates generalization along three respects: ScanNet~\cite{dai2017scannet} introduces unseen scenes and objects, Stereo4D~\cite{jin2025stereo4d} provides real-world depth estimated from stereo disparity instead of commonly used depth sensors, and SUNRefer~\cite{liu2021refer} introduces out-of-domain natural-language instructions.

\textbf{ScanNet~\cite{dai2017scannet}.}
\ours~ achieves 59.9\% $\mathrm{AP}_D$ with depth input, surpassing WildDet3D~\cite{huang2026wilddet3d} by 2.3\%, despite the latter being trained on a more diverse collection of data sources. Notably, introducing depth yields only a marginal improvement for WildDet3D (1.1\%), suggesting its limited ability to integrate geometric cues with out-of-distribution semantics. In contrast, our method gains 23.5\% from depth input, showing that it effectively combines semantics with explicit 3D geometry in unseen scenes and objects.

\textbf{Stereo4D~\cite{jin2025stereo4d}.}
Incorporating depth brings \ours~ a huge 41.7\% improvement in $\mathrm{AP}_D$. Although WildDet3D~\cite{huang2026wilddet3d} also achieves a substantial gain of 20.2\%, our improvement is more than twice as large. These results demonstrate the strong generalization of our model across depth data from different acquisition sources.

\textbf{SUNRefer~\cite{liu2021refer}.}
\ours~ achieves 37.4\% $\mathrm{Acc}_{0.5}$ and 62.4\% $\mathrm{Acc}_{0.25}$, outperforming the second one by 1.5\% and 12.8\%, respectively. Even without depth input, our method surpasses all competitors on $\mathrm{Acc}_{0.25}$, demonstrating its ability to identify targets referred to by out-of-distribution instructions. Notably, unlike compared methods~\cite{chen2020scanrefer,liu2021refer} fine-tuned on SUNRefer, our model is evaluated without specific fine-tuning, and our training data contain no natural-language instructions associated with SUN RGB-D~\cite{song2015sunrgbd} images. This shows that the learned instruction understanding generalizes to unseen image–instruction correspondences.

\begin{table}[t]
\centering
\caption{Ablation study of model designs. All variants are trained using 10\% of ArcheOne-3D-Data.}
\label{tab:ablation_model}

\setlength{\tabcolsep}{2.25pt}
\setlength{\aboverulesep}{1pt}
\setlength{\belowrulesep}{1pt}
\begin{tabular*}{\linewidth}{@{\extracolsep{\fill}}l*{16}{c}@{}}
\toprule
\rowspanheader{Method}
& \multicolumn{2}{c}{\twolineheader{2D Box}{Prompt}}
& \multicolumn{2}{c}{\twolineheader{2D Point}{Prompt}}
& \multicolumn{2}{c}{\twolineheader{Label}{Prompt}}
& \multicolumn{2}{c}{\twolineheader{Category-aware}{Description}}
& \multicolumn{2}{c}{\twolineheader{Category-free}{Description}}
& \multicolumn{2}{c}{\twolineheader{Knowledge}{Reasoning}}
& \multicolumn{2}{c}{\twolineheader{Spatial}{Reasoning}}
& \multicolumn{2}{c}{Overall} \\
\cmidrule(lr){2-3}
\cmidrule(lr){4-5}
\cmidrule(lr){6-7}
\cmidrule(lr){8-9}
\cmidrule(lr){10-11}
\cmidrule(lr){12-13}
\cmidrule(lr){14-15}
\cmidrule(lr){16-17}
& $\mathrm{AP}_I$ & $\mathrm{AP}_D$
& $\mathrm{AP}_I$ & $\mathrm{AP}_D$
& $\mathrm{AP}_I$ & $\mathrm{AP}_D$
& $\mathrm{AP}_I$ & $\mathrm{AP}_D$
& $\mathrm{AP}_I$ & $\mathrm{AP}_D$
& $\mathrm{AP}_I$ & $\mathrm{AP}_D$
& $\mathrm{AP}_I$ & $\mathrm{AP}_D$
& $\mathrm{AP}_I$ & $\mathrm{AP}_D$ \\
\midrule

\ours~
& 11.7 & 28.2
& \underline{10.5} & \underline{27.8}
& \underline{8.5} & 21.5
& 9.0 & \underline{24.5}
& \underline{9.7} & \underline{25.4}
& 8.4 & \underline{23.6}
& 4.8 & 13.0
& 8.9 & \underline{23.5} \\

\quad \textit{Depth as 3D PE}
& 10.6 & 26.2
& 9.0 & 25.1
& 7.3 & 19.6
& 8.5 & 24.2
& 8.6 & 23.8
& \underline{8.5} & 22.4
& 4.1 & 11.4
& 8.1 & 21.8 \\

\quad \textit{w/ DepthAnything3}~\cite{lin2025depth}
& \textbf{12.7} & \textbf{29.5}
& \textbf{10.7} & \textbf{28.6}
& 8.4 & \underline{22.7}
& \textbf{10.5} & \textbf{27.4}
& \textbf{10.4} & \textbf{26.0}
& \textbf{9.1} & \textbf{24.0}
& \underline{5.4} & \textbf{13.9}
& \textbf{9.6} & \textbf{24.6} \\

\quad \textit{w/ DeFM}~\cite{patel2026defm}
& \underline{11.8} & \underline{28.6}
& 9.5 & 26.4
& \textbf{9.8} & \textbf{25.5}
& \underline{9.1} & 24.2
& 8.8 & 22.8
& \textbf{9.1} & \textbf{24.0}
& \textbf{5.5} & 13.0
& \underline{9.0} & 23.2 \\

\quad \textit{Textual 2D prompt}
& 10.9 & 27.3
& 9.7 & 27.0
& 7.6 & 20.5
& 8.8 & 24.3
& 8.7 & 23.7
& 8.1 & 22.3
& 5.0 & \underline{13.2}
& 8.4 & 22.6 \\

\quad \textit{Intrinsic Norm}~\cite{cheng2026gr3d}
& 8.8 & 23.9
& 8.4 & 24.2
& 6.5 & 18.0
& 7.7 & 21.6
& 8.4 & 23.0
& 7.6 & 20.5
& 3.7 & 12.1
& 7.3 & 20.5 \\

\midrule

\ours{} w/~depth
& \underline{40.9} & \textbf{76.9}
& \textbf{37.2} & \textbf{76.7}
& \textbf{28.5} & \textbf{56.8}
& \textbf{33.7} & \textbf{68.5}
& \textbf{31.9} & \textbf{65.3}
& \textbf{29.5} & \textbf{60.3}
& \textbf{18.1} & \underline{37.4}
& \textbf{31.4} & \textbf{63.2} \\

\quad \textit{Depth as 3D PE}
& 29.6 & 64.1
& 26.7 & 63.2
& 20.8 & 46.1
& 23.7 & 55.4
& 23.2 & 54.0
& 21.7 & 50.2
& 12.5 & 30.8
& 22.6 & 52.0 \\

\quad \textit{w/ DepthAnything3}~\cite{lin2025depth}
& 12.4 & 29.4
& 10.8 & 28.2
& 8.4 & 22.3
& 10.6 & 27.1
& 10.3 & 26.0
& 9.3 & 24.0
& 5.4 & 13.8
& 9.6 & 24.4 \\

\quad \textit{w/ DeFM}~\cite{patel2026defm}
& 19.5 & 44.4
& 17.2 & 43.9
& 14.1 & 34.3
& 16.1 & 40.4
& 15.9 & 38.6
& 14.1 & 35.7
& 7.7 & 20.4
& 14.9 & 36.8 \\

\quad \textit{Textual 2D prompt}
& \textbf{41.1} & \underline{76.7}
& \underline{36.0} & \underline{75.7}
& \underline{27.5} & \underline{55.8}
& \underline{32.5} & 66.3
& \underline{30.9} & \underline{65.0}
& \underline{28.0} & 57.7
& 17.4 & 35.9
& \underline{30.5} & \underline{61.9} \\

\quad \textit{Intrinsic Norm}~\cite{cheng2026gr3d}
& 35.5 & 73.4
& 32.8 & 71.8
& 25.8 & 54.7
& 30.5 & \underline{66.5}
& 29.4 & 64.6
& 27.2 & \underline{58.7}
& \underline{17.9} & \textbf{38.5}
& 28.4 & 61.2 \\

\bottomrule
\end{tabular*}
\end{table}

\subsection{Ablation Study}

\textbf{Effectiveness of Model Designs. }
Tab.~\ref{tab:ablation_model} compares our designs for accommodating heterogeneous inputs (depth, 2D prompts, and camera parameters) with alternatives, using 10\% of the training data for efficiency.

First, we examine how depth information is incorporated. Replacing independent spatial tokens with 3D positional embeddings (3D PE) fused into visual tokens degrades performance both with and without depth input. This suggests that direct fusion not only limits the effective use of depth information but may also interfere with the visual representations learned from RGB observations.

Second, we investigate the choice of depth encoder. Replacing Lingbot-Depth~\cite{tan2026masked} with DepthAnything3~\cite{lin2025depth}, which lacks metric depth input, or DeFM~\cite{patel2026defm}, which lacks RGB semantics, substantially reduces performance in the depth-enabled setting, highlighting the importance of combining appearance semantics with metric geometry. Notably, DepthAnything3D yields nearly identical performance with and without depth input, suggesting that \ours~ already learns rich spatial representations from RGB alone, leaving little that DepthAnything3D can add.

Finally, we also compare alternative designs for incorporating 2D prompts and camera parameters. When 2D prompts are provided directly as text, performance degrades slightly not only on 2D-prompted detection tasks, but also on other natural language instruction tasks. This suggests that text-based 2D prompts interfere with learning from textual instructions. To incorporate camera parameters, we evaluate an intrinsic-aware normalization~\cite{cheng2026gr3d} strategy that rescales images according to focal length so all images share the same field of view, which also degrades performance across most tasks. Overall, these results support that our input adaptations accommodate diverse inputs while exploiting the inherent capabilities of the MLLM backbone.

\begin{figure}[t]
        \centering
        \includegraphics[trim=3.7bp 0bp 3bp 0bp,clip,width=\wd\oodresultsbox]{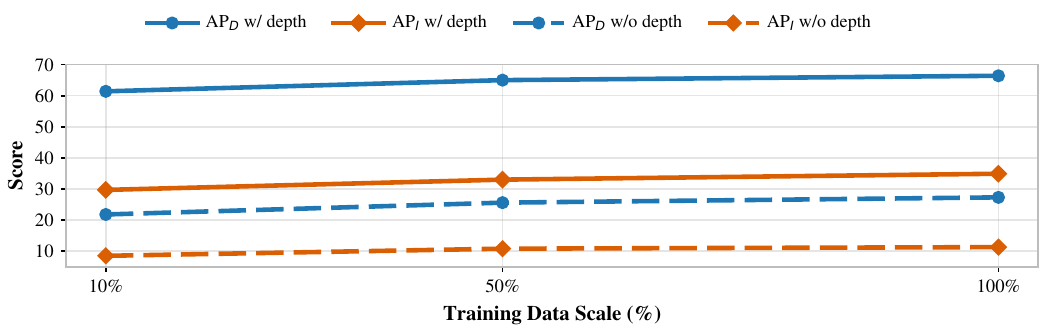}
        \caption{Scaling behavior of \ours.}
        \label{fig:data_scaling}
\end{figure}

\textbf{Data Scaling.}
As shown in Fig.~\ref{fig:data_scaling}, increasing the training data scale consistently improves grounding performance across both $\mathrm{AP}_I$ and $\mathrm{AP}_D$, with and without depth input. Notably, the performance gains gradually diminish as the data scale increases, suggesting a trend toward saturation.

\subsection{Embodied Manipulation Transfer}
We compare VLA policies initialized from \ours~ and Qwen3.5-4B~\cite{qwen3.5}. All experiments follow the training and evaluation settings of StarVLA-OFT~\cite{community2026starvla}, differing only in the pretrained foundation. We evaluate on LIBERO~\cite{liu2023libero} and RoboTwin2.0~\cite{chen2025robotwin} C2C setting, which means training and evaluation are both on clean environments.

\begin{wraptable}[7]{r}{0.42\linewidth}
\vspace{-\intextsep}
\centering
\captionsetup{font=tablefont,position=top,skip=4pt,justification=centering}
\caption{Embodied manipulation performance on LIBERO and RoboTwin2.0 C2C setting.}
\label{tab:vla-compare}
\setlength{\tabcolsep}{6pt}
\begin{tabular*}{\linewidth}{@{\extracolsep{\fill}}lcc@{}}
\toprule

Foundation Model
& LIBERO~\cite{liu2023libero}
& RoboTwin2.0~\cite{chen2025robotwin} \\
\midrule
Qwen3.5-4B~\cite{qwen3.5}
& 97.3
& 52.1
\\
\ours
& \textbf{97.5}
& \textbf{56.3} \\
\bottomrule
\end{tabular*}
\end{wraptable}
As shown in Tab.~\ref{tab:vla-compare}, \ours~ achieves a 4.2\% improvement on RoboTwin2.0 C2C while maintaining an advantage of 0.2\% on LIBERO. These results suggest that the spatial grounding capabilities learned by \ours~ can benefit downstream manipulation tasks. Notably, our pretraining data consists entirely of general scenes without embodied data, indicating the potential of 3D grounding pretraining for robotic manipulation.

\section{Conclusion}
\label{sec:conclusion}
We propose \ours, a 3D-native MLLM that directly grounds objects in metric 3D space from diverse natural-language instructions and visual prompts. To support this capability, we construct \ourdata, a large-scale dataset spanning seven grounding tasks, including description-based referring, knowledge reasoning, and spatial reasoning. Through unified training, \ours~ learns to connect instruction understanding with precise 3D localization, while optional depth input further improves geometric accuracy. \ours~ outperforms specialist detectors and spatially aware MLLMs, and its capabilities transfer to embodied manipulation, highlighting the potential of 3D-native grounding as a foundation for spatially capable MLLMs.

\section*{LLM Usage Statement}
We used Qwen3.7 to assist with dataset annotation, and ChatGPT (OpenAI) and Claude (Anthropic) to assist with code review and manuscript editing. All AI-generated content was carefully reviewed and verified by the authors, who take full responsibility for the final manuscript and the reported findings.

\FloatBarrier
{\small
\bibliographystyle{archeone_arxiv}
\bibliography{reference}
}

\clearpage
\beginappendix

\section{Dialogue Templates}
\label{sec:supp_templates}

All seven grounding tasks share a single dialogue format consisting of a system prompt, a user turn carrying the observation and the instruction, and an assistant turn containing the structured 3D answer. The tasks differ only in the instruction sentence and in the cardinality constraint of the requested output. We list the templates used for training and evaluation below.

\begin{table}[!ht]
\centering
\captionsetup{skip=4pt}
\caption{Instruction templates of the seven grounding tasks. \textit{\{category\}} denotes an object category, \textit{\{description\}} a free-form~natural-language description, \textit{\{question\}} a knowledge-reasoning question, and \textit{\{anchor\}} a description of the reference object. }
\label{tab:supp_templates}
\begin{tabularx}{\linewidth}{@{}l@{\quad}X@{}}
\toprule
Task & Instruction template \\
\midrule
Label prompt &
Locate all instances of \textit{\{category\}} and provide their 3D bounding boxes in camera coordinates. Order the output JSON array from left to right in the image; if objects have similar horizontal positions, order them from near to far by camera depth. \\
2D box prompt &
The target object is indicated by the 2D bounding box \texttt{\textless{}bbox\textgreater{}} in the original image pixel coordinate system (origin at the top-left, x points right, y points downward; box format is [x1, y1, x2, y2]). Locate the single boxed object and provide its 3D bounding box in camera coordinates.\\
2D point prompt &
The target object is indicated by the 2D point coordinate \texttt{\textless{}point\textgreater{}} in the original image pixel coordinate \mbox{system}~(origin at the top-left, x points right, y points downward). Locate the single object containing this~point and~provide its 3D bounding box in camera coordinates. \\
Category-aware &
Locate the object described as ``\textit{\{description\}}'' and provide its 3D bounding box in camera coordinates. \newline{\color{gray}The description explicitly contains the target category, \eg, ``the camel between the other two camels''.}\\
Category-free &
Locate the object described as ``\textit{\{description\}}'' and provide its 3D bounding box in camera coordinates. \newline{\color{gray}The description does not mention the target category, \eg, ``the player standing on the far right holding a bat downwards''.}  \\
Knowledge reasoning &
Locate the object described as ``\textit{\{description\}}'' and provide its 3D bounding box in camera coordinates. \emph{or}\; Answer the following question about the image: ``\textit{\{question\}}'' Then provide the target object's 3D bounding box in camera coordinates. \\
Spatial reasoning &
\emph{Spatial relation:} Locate the \textit{\{category\}} whose 3D center is \textit{\{relation\}} the object described as ``\textit{\{anchor\}}'', and provide its 3D bounding box in camera coordinates. \\
& \emph{Distance range:} Locate all \textit{\{category\}} instances whose 3D centers are \textit{\{$d_1$\}} to \textit{\{$d_2$\}} meters from the object described as ``\textit{\{anchor\}}'', and provide their 3D bounding boxes in camera coordinates. \\
\bottomrule
\end{tabularx}
\end{table}

\begin{table}[!ht]
\centering
\captionsetup{justification=raggedright,skip=4pt}
\caption{Output-format sentences appended to the instruction. \texttt{\textless{}SCHEMA\textgreater{}} stands for \texttt{`[\{"bbox\_3d":[x\_center, y\_center,~z\_center, x\_size, y\_size, z\_size, roll, pitch, yaw], "label":"category"\}]`}.}
\label{tab:supp_formats}
\begin{tabularx}{\linewidth}{@{}l>{\raggedright\arraybackslash}X@{}}
\toprule
Type & Templates\\
\midrule
Single-instance & Please format your answer as a JSON array with exactly one object: \texttt{\textless{}SCHEMA\textgreater{}}.\\
Multi-instance & Please format your answer as a JSON array containing all matching entries: \texttt{\textless{}SCHEMA\textgreater{}}.  \\
\bottomrule
\end{tabularx}
\end{table}

\paragraph{System prompt.}
The shared system prompt defines the coordinate conventions and output schema, ensuring consistent interpretation of 3D predictions across all tasks:

\noindent\fbox{\parbox{\dimexpr\linewidth-2\fboxsep-2\fboxrule\relax}{
\small\ttfamily\raggedright
You are an expert in 3D object detection. The camera coordinate system has the X-axis pointing right, Y-axis downward, and Z-axis forward, with the origin at the camera; this is also the world coordinate system (extrinsic matrix [[1,0,0,0],[0,1,0,0],[0,0,1,0]]). Output each 3D bounding box in valid JSON format as: [\{"bbox\_3d":[x\_center, y\_center, z\_center, x\_size, y\_size, z\_size, roll, pitch, yaw],"label":"category"\}], where centers are in meters in camera coordinates, sizes are in meters along XYZ when rotation is zero, and roll/pitch/yaw are Euler angles normalized to (-1, 1).
}}

\noindent\fbox{\parbox{\dimexpr\linewidth-2\fboxsep-2\fboxrule\relax}{
\textbf{User turn.}
Every user turn follows the layout

{\small\raggedright\noindent
\texttt{\textless{}image\textgreater{}}\;[\texttt{\textless{}depth\textgreater{}}]\;\texttt{The camera intrinsic matrix is K = [[$f_x$, 0, $c_x$], [0, $f_y$, $c_y$], [0, 0, 1]].}
\mbox{\textit{\{Instruction\}}\enspace\textit{\{Output format\}}}\par}
}}

where \texttt{\textless{}image\textgreater{}} is replaced by the visual tokens and the optional \texttt{\textless{}depth\textgreater{}} placeholder is replaced by the spatial tokens produced by the depth branch. It is omitted for samples without depth input (Sec.~\ref{sec:method}). The camera intrinsics are written as plain text. For 2D-prompted tasks, the instruction contains a \texttt{\textless{}bbox\textgreater{}} or \texttt{\textless{}point\textgreater{}} placeholder. The placeholder is replaced by a single prompt token obtained from the SAM2 prompt encoder and a learnable aligner.

\textbf{Instruction and output-format templates.}
Tab.~\ref{tab:supp_templates} lists the instruction template of each task, and Tab.~\ref{tab:supp_formats} lists the output-format sentences that close the user turn. Single-instance tasks require exactly one box, whereas multi-instance grounding ask for all matching instances.
For spatial reasoning, \textit{\{relation\}} takes one of eight values defined on the metric 3D centers in camera coordinates, including \emph{closest to}, \emph{farthest from}, \emph{farthest to the left of}, \emph{farthest to the right of}, \emph{farthest in front of}, \emph{farthest behind}, \emph{highest above}, and \emph{lowest below}.
The anchor description is taken from the existing annotation of the reference object, requiring semantic identification of the anchor and reasoning about 3D relations.

\textbf{Assistant turn.}
The response is a JSON array with one entry per referred object. Each entry contains the 9-D box, \ie, the metric center $(x,y,z)$, the metric size along the object axes, and the Euler angles (roll, pitch, yaw) divided by $\pi$, together with the predicted category label. Numbers are written with six decimals. The rotation is recovered as $\mathbf{R}=\mathbf{R}_z(\pi\,\mathrm{yaw})\,\mathbf{R}_y(\pi\,\mathrm{pitch})\,\mathbf{R}_x(\pi\,\mathrm{roll})$.

\begin{table}[!t]
\centering
\captionsetup{skip=2pt}
\caption{Results on Omni3D.}
\label{tab:omni3d}

\setlength{\tabcolsep}{1.5pt}
\setlength{\aboverulesep}{1pt}
\setlength{\belowrulesep}{1pt}
\setlength{\cmidrulesep}{1pt}
\begin{tabular*}{\linewidth}{@{\extracolsep{\fill}}l*{13}{c}@{}}
\toprule

\rowspanheader{Method}
& \multicolumn{2}{c}{KITTI}
& \multicolumn{2}{c}{nuScenes}
& \multicolumn{2}{c}{SUN-RGBD}
& \multicolumn{2}{c}{Hypersim}
& \multicolumn{2}{c}{ARKitScenes}
& \multicolumn{2}{c}{Objectron}
& \rowspanheader{$\mathrm{AP}_I$} \\
\cmidrule(lr){2-3}
\cmidrule(lr){4-5}
\cmidrule(lr){6-7}
\cmidrule(lr){8-9}
\cmidrule(lr){10-11}
\cmidrule(lr){12-13}
& $\mathrm{AP}_I$ & $\mathrm{AP}_I@15$
& $\mathrm{AP}_I$ & $\mathrm{AP}_I@15$
& $\mathrm{AP}_I$ & $\mathrm{AP}_I@15$
& $\mathrm{AP}_I$ & $\mathrm{AP}_I@15$
& $\mathrm{AP}_I$ & $\mathrm{AP}_I@15$
& $\mathrm{AP}_I$ & $\mathrm{AP}_I@15$
& \\
\midrule

Cube R-CNN~\cite{brazil2023omni3d}
&15.33 & --
&\textbf{41.7} & --
&\underline{50.8} & --
& 7.5 &--
& 32.5 &--
& 30.1 &--
& 23.3 \\
OVMono3D~\cite{yao2026open}
& 15.2 &--
& \underline{41.6} &--
& \textbf{58.9} &--
& 7.8 &--
& 25.5 &--
& 24.3 & --
& 23.0 \\

DetAny3D~\cite{zhang2025detect}
& \textbf{31.6} & \textbf{44.3}
& 31.0 & \textbf{41.0}
& 19.0 & 26.6
& 7.2 & 11.4
& 46.1 & 59.6
& 54.4 & \underline{72.5}
& 24.9 \\

GR3D w/ depth~\cite{cheng2026gr3d}
& 14.8 & 22.2
& 16.6 & 23.0
& 31.6 & 43.5
& \underline{10.9} & \underline{16.4}
& 52.5 & 67.5
& 54.3 & 71.7
& 25.4 \\

\midrule

\ours~
& \underline{21.8} & \underline{32.3}
& 20.8 & \underline{29.4}
& 32.1 & \underline{44.7}
& 10.1 & 15.2
& \underline{54.8} & \underline{69.2}
& \underline{60.4} & \textbf{75.9}
& \underline{26.7} \\

\ours{} w/~depth
& 21.5 & \underline{32.3}
& 21.0 & \underline{29.4}
& 45.4 & \textbf{62.6}
& \textbf{18.9} & \textbf{27.4}
& \textbf{64.2} & \textbf{76.6}
& \textbf{60.7} & \textbf{75.9}
& \textbf{33.6}\\

\bottomrule
\end{tabular*}
\end{table}

\section{More Experiments}
\subsection{Result on Omni3D}
Tab.~\ref{tab:omni3d} presents the comparison with representative 3D grounding methods on Omni3D~\cite{brazil2023omni3d}. Even without depth input, ArcheOne-3D achieves the best overall $\mathrm{AP}_I$ of 26.7\% among the compared methods, outperforming specialized detection models such as OVMono3D~\cite{yao2026open} and the MLLM-based grounding model GR3D~\cite{cheng2026gr3d}. Notably, although GR3D incorporates depth information and employs intermediate 2D predictions to facilitate 3D localization, our model outperforms it by directly predicting 3D bounding boxes without depth input. This further demonstrates the effectiveness of our native 3D grounding paradigm. Incorporating depth information substantially improves our overall $\mathrm{AP}_I$ from 26.7\% to 33.6\%, surpassing GR3D by 8.2\% and highlighting our model's ability to exploit explicit geometric information.

\begin{figure}[tp]
    \centering
    \captionsetup{skip=5pt}
    \includegraphics[width=0.87\linewidth]{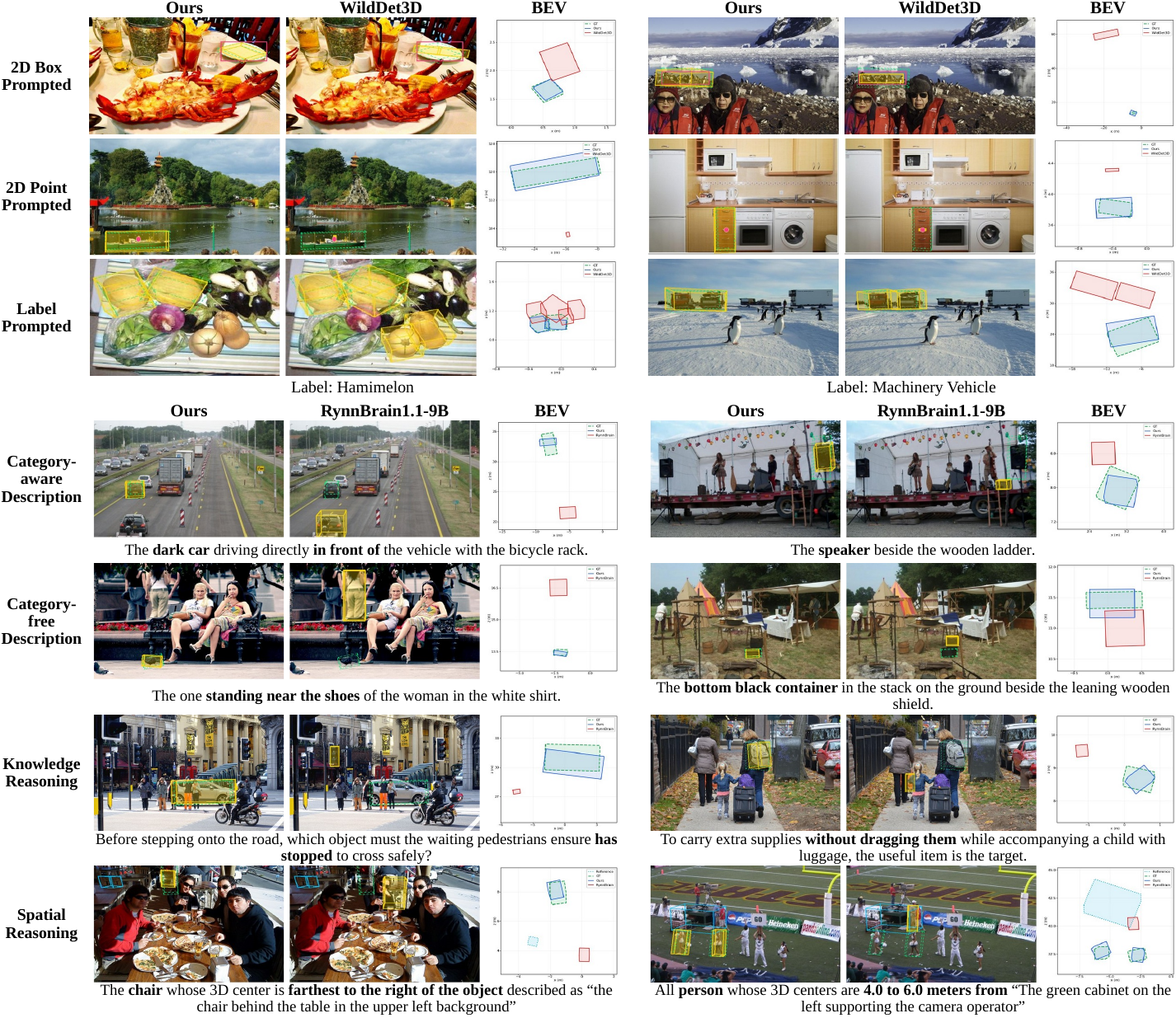}
    \caption{Qualitative comparison between \ours{} and other approaches. In the BEV visualizations, solid blue and red boxes denote predictions from \ours~ and the compared methods, respectively. Dashed green boxes indicate ground-truth boxes, while dashed blue boxes mark reference objects for spatial reasoning. Our method performs better in both target identification and spatial prediction.}
    \label{fig:app_visualization}
\end{figure}

\begin{figure}[tp]
    \centering
    \captionsetup{skip=5pt}
    \includegraphics[trim=7bp 5bp 5.5bp 6bp,clip,width=0.87\linewidth]{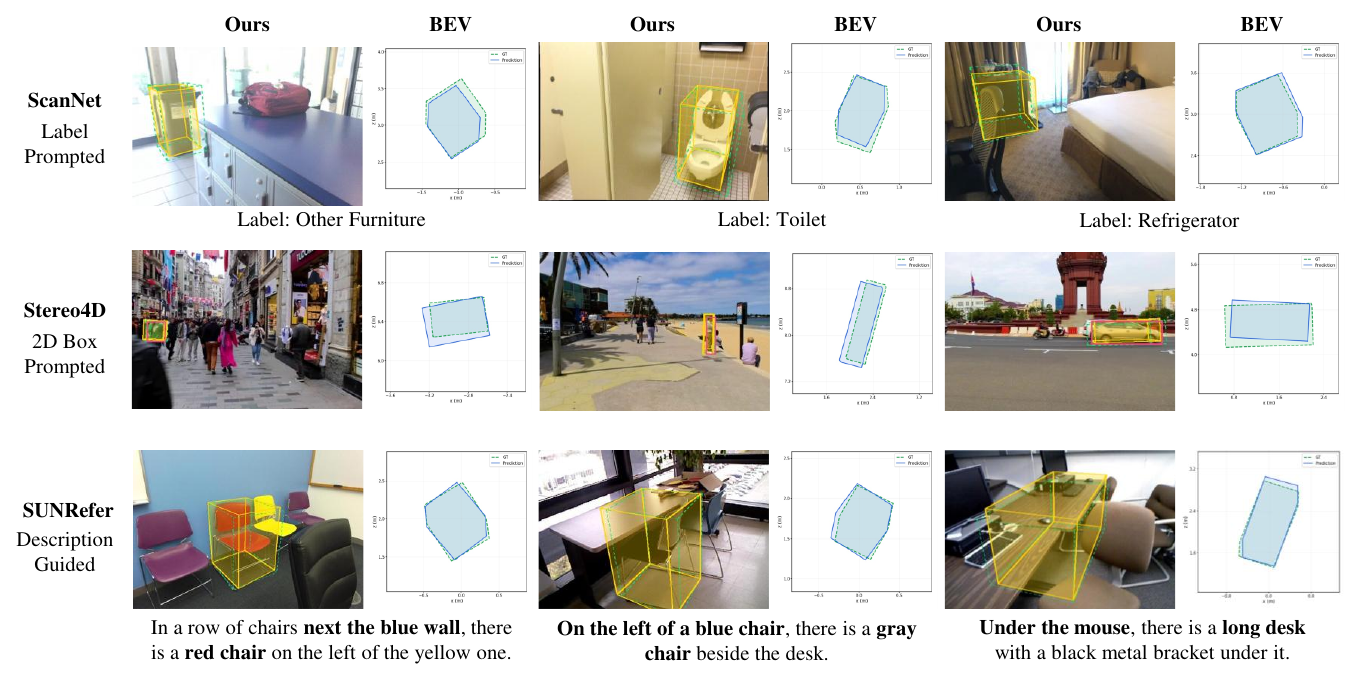}
    \caption{Qualitative results on out-of-domain benchmarks. In the BEV visualizations, solid blue boxes denote our predictions, while dashed green boxes indicate ground-truth 3D bounding boxes.}
    \label{fig:ood_visualization}
\end{figure}

\subsection{Qualitative Results}

We provide qualitative results to demonstrate the superiority of \ours. Fig.~\ref{fig:app_visualization} compares \ours~ with other methods, showing more accurate metric 3D bounding box estimation and better understanding of diverse instructions to identify the correct targets. Fig.~\ref{fig:ood_visualization} presents visualizations on out-of-domain benchmarks, demonstrating that the native 3D grounding capability of \ours~ generalizes effectively to unseen scenes, depth data, and language descriptions, enabling accurate target localization.

\end{document}